\documentclass[11pt]{article}

\usepackage[final]{acl}

\usepackage{times}
\usepackage{latexsym}
\usepackage{amsmath}
\usepackage{amssymb}
\usepackage{amsfonts}
\usepackage{booktabs}
\usepackage{tabularx}

\usepackage[T1]{fontenc}
\usepackage[utf8]{inputenc}
\usepackage{microtype}
\usepackage{inconsolata}
\usepackage{graphicx}
\usepackage{tikz}
\usetikzlibrary{arrows.meta,positioning,fit,backgrounds}

\usepackage[utf8]{inputenc}

\usepackage{microtype}

\usepackage{inconsolata}

\usepackage{graphicx}
\usepackage{tikz}
\usetikzlibrary{arrows.meta,positioning,fit}

\title{SyntDiaLLM: Syntax-aware Continual Pre-training for Dialects of English}

\author{
 \textbf{Rashini Liyanarachchi\textsuperscript{1}},
 \textbf{Aditya Joshi\textsuperscript{1}},  \textbf{Diptesh Kanojia\textsuperscript{2}}\\
 \textsuperscript{1}University of New South Wales (UNSW), Sydney, Australia\\
  \textsuperscript{2} University of Surrey, Guildford, United Kingdom.
\\
 \small{
   \textbf{Correspondence:} \href{mailto:email@domain}{r.liyanarachchi\_lekamlage@unsw.edu.au}
 }
}

\begin{document}
\maketitle

\begin{abstract}
We present a syntax-aware approach to continually pre-train language models for dialects of English: \textsc{SyntDiaLLM}. It combines next-token prediction, multi-token lookahead ($t+2$), and dependency tree-depth supervision with progressive dialect exposure ($15$\%, $40$\%, and $75$\% of the training mix). Utilising the Australian, Singaporean, Nigerian, and US English corpora from the International Corpus of English, we first visualise the relationships between our dialects of interest. Across three random seeds on a held-out dialectal benchmark ($1{,}000$ pairs per variety), \textsc{SyntDiaLLM} substantially lowers perplexity relative to unadapted baselines while achieving preference accuracy comparable to standard next-token continual pre-training (NTP-CPT). On zero-shot evaluation on the Quora Question Pairs task from GLUE ($N{=}2{,}000$), \textsc{SyntDiaLLM} on GPT-2 achieves $44.23$\% standard accuracy compared with $42.60$\% for base GPT-2 and $41.08$\% for NTP-CPT. Across Australian, Nigerian, and Singaporean morphosyntactic perturbations, it achieves a mean accuracy of $46.16$\%, compared with $42.91$\% for NTP-CPT. 
\end{abstract}

\section{Introduction}

Large language models (LLMs) perform unevenly across language varieties and dialects, with persistent gaps in accuracy and robustness between dominant varieties such as US English 
and other national and regional varieties of English~\cite{zampieri2020natural,joshi2025_csur}. Synthetically applied morphosyntactic variation has been shown to degrade downstream comprehension and generation quality in terms of NLU tasks \cite{ziems2023multivalue}. A recent work, DiaLLM~\cite{painter-etal-2026-diallm}, continually pre-trains LLMs on dialectal corpora but reports a ``robustness--generation gap'', \textit{i.e.}, adapted models understand dialectal English better but still generate standard, US-leaning English; highlighting limitations in standard next-token prediction (NTP) and post-training alignment in resolving underlying representation limitations. Our work brings these two strands together, combining continual pre-training with attention to syntactic variations. 

Syntactic structure plays a central role in shaping dialectal variation across English varieties, as clause ordering, auxiliary usage, and dependency relations differ systematically across speech communities \cite{greenbaum1991ice,ziems2023multivalue,kortmann2025introducing}. When continual pre-training relies solely on standard next-token prediction without structural supervision, models may overfit to surface token patterns without explicitly accounting for underlying grammatical relationships.

In this paper, we propose \textsc{SyntDiaLLM}, a syntax-aware continual pre-training framework that pairs gradual dialect curriculum mixing with multi-token prediction \cite{gloeckle2024mtp} and dependency-derived syntactic supervision \cite{honnibal2020spacy}. By anchoring representations to tree-depth and lookahead supervision during progressive adaptation, \textsc{SyntDiaLLM} aims to learn dialectal patterns while retaining structural linguistic information.

We evaluate on four varieties of English: Australian (ICE-AUS), Singaporean (ICE-SIN), Nigerian (ICE-NIG), and US (ICE-USA) \cite{greenbaum1991ice}, and compare unadapted baselines, standard next-token continual pre-training (NTP-CPT), and the full \textsc{SyntDiaLLM} framework across both 6-layer DistilGPT-2 (82M) and 12-layer GPT-2 (124M) backbones. We further investigate the contributions of individual components through structural ablations on GPT-2 across three random seeds.

On the same GPT-2 backbone, our syntax-aware adaptation improves standard QQP accuracy by $1.63$ percentage points over \texttt{gpt2\_base} ($42.60$\% $\rightarrow$ $44.23$\%) and by $3.15$ percentage points over \texttt{gpt2\_ntp\_cpt} ($41.08$\% $\rightarrow$ $44.23$\%), while outperforming \texttt{gpt2\_base} by $2.95$--$4.47$ percentage points across Australian, Nigerian, and Singaporean dialect perturbations. Compared with standard NTP-CPT, \textsc{SyntDiaLLM} improves mean dialect-perturbed accuracy by $3.25$ percentage points, suggesting complementary benefits from incorporating structural supervision during continual pre-training.

\section{Motivation}
Adapting a standard causal language model to regional English varieties poses a structural optimization challenge: when continual pre-training relies solely on local next-token prediction over high-dialect mixtures, updates may overfit surface lexical cues without explicitly accounting for underlying grammatical representations. For example, comparing Singaporean English to US English, speakers may omit auxiliaries or copulas in predicate and aspectual constructions, such as contrasting \emph{``He has already finished his work''} with \emph{``He already finish work''}, which changes surface word order, function-word usage, and syntactic dependency depth. Across dialects, these structural shifts also coincide with cross-dialect lexical and tokenization differences, such as low vocabulary overlap between Nigerian English and US English and higher perplexity when models transfer across varieties \cite{ziems2023multivalue}.

Dialectal constructions often span multiple tokens, such as with serial verb patterns, particle placement, or non-standard tense-aspect marking. Multi-token prediction (MTP)~\cite{gloeckle2024mtp}, which trains a model to predict multiple future tokens at once, has been shown to encourage longer-range planning and richer internal representations. This makes lookahead and lightweight syntactic guidance \cite{honnibal2020spacy} natural complements to next token prediction and progressive curriculum mixing. In early continual pre-training runs, jumping abruptly to heavy dialect mixing also caused unstable updates and loss spikes, motivating a gradual curriculum across dialect proportions (15\%, 40\%, and 75\% dialectal text). We therefore hypothesise that pairing a staged dialect curriculum with multi-token prediction and explicit syntactic supervision will encourage models to capture broader structural relationships and grammatical hierarchy across English varieties rather than relying on fragile surface token transitions.

\section{Methodology}
\begin{figure*}
    \centering
    \includegraphics[width=1\linewidth]{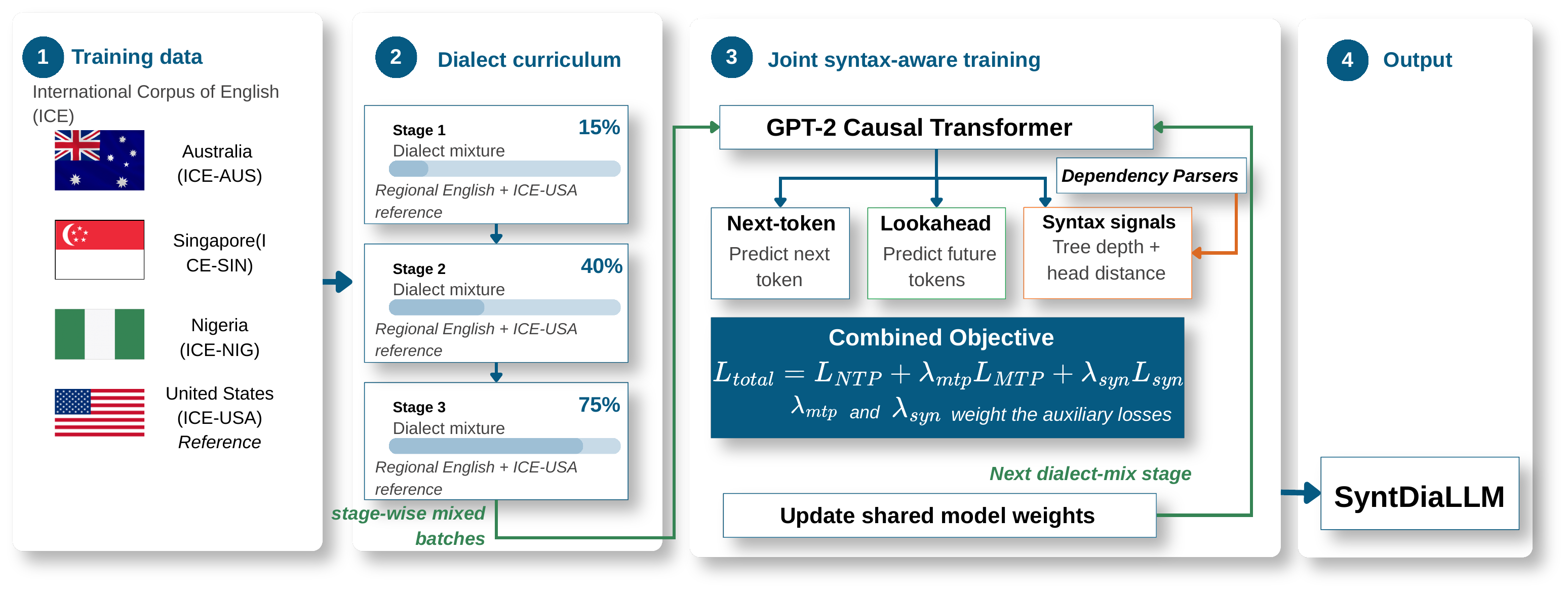}
   \caption{Overview of our syntax-aware continual pre-training pipeline (\textsc{SyntDiaLLM}), progressing from (1) International Corpus of English (ICE) dialect and reference data to (2) progressive dialect curriculum mixing (15\%, 40\%, and 75\%), (3) joint syntax-aware training over a GPT-2 causal transformer with next-token prediction, lookahead ($t+2$), and dependency tree-depth supervision, and (4) the resulting syntax-aware continual pre-trained model.}
\label{fig:system_diagram}
\end{figure*}

Figure~\ref{fig:system_diagram} outlines our continual pre-training pipeline across four broad stages: training data preparation, progressive dialect curriculum mixing, joint syntax-aware training, and model output, which we detail in the subsections below.
\subsection{Mathematical Formulation}

Given a tokenized sequence $x = (x_1, x_2, \dots, x_T)$ with hidden representation $h_t \in \mathbb{R}^d$ from a GPT-2 backbone, standard next-token prediction (NTP) minimizes the causal cross-entropy loss over each position $t$:
\begin{equation}
\mathcal{L}_{\text{NTP}} = -\frac{1}{T-1} \sum_{t=1}^{T-1} \log P_{\theta}(x_{t+1} \mid x_{\le t})
\end{equation}

To encourage broader contextual planning across dialectal clauses and multi-word expressions, we pair next-token prediction with multi-token prediction (MTP) \cite{gloeckle2024mtp} over a lookahead horizon (such as $t+2$ or $K$ future tokens):
\begin{equation}
\mathcal{L}_{\text{MTP}} = -\frac{1}{(T-K)K} \sum_{t=1}^{T-K} \sum_{k=1}^{K} \log P_{\theta}^{(k)}(x_{t+k} \mid x_{\le t})
\end{equation}


To induce syntax awareness, we add a syntactic supervision loss ($\mathcal{L}_{\text{depth}}$) derived from dependency parses. In our syntax-aware model (\textsc{SyntDiaLLM}), an auxiliary regression head $f_{\text{syn}}$ predicts sentence-level dependency tree depth $\hat{y}_{i}^{\text{depth}} = f_{\text{syn}}(\overline{h}_{i})$ from pooled backbone representations $\overline{h}_{i}$ (derived from $\{h_{t}\}_{t=1}^{T_{i}}$) and compares it against the target parse tree depth, defined for a parse tree $T$ as the maximum root-to-leaf path length $d(T) = \max_{v \in \text{Leaves}(T)} \text{path\_length}(r,v)$ using a mean absolute error (MAE) loss:

\begin{equation}
\mathcal{L}_{\text{depth}} = \frac{1}{N_{\text{syn}}} \sum_{i=1}^{N_{\text{syn}}} \left| \hat{y}_i^{\text{depth}} - y_i^{\text{depth}} \right|
\end{equation}


Combining these components yields the overall continual pre-training objective:
\begin{equation} \label{total_loss}
\mathcal{L}_{\text{total}} = \mathcal{L}_{\text{NTP}} + \lambda_{\text{mtp}} \mathcal{L}_{\text{MTP}} + \lambda_{\text{syn}} \mathcal{L}_{\text{depth}}
\end{equation}

where $\lambda_{\text{mtp}}$ and $\lambda_{\text{syn}}$ weight the auxiliary lookahead and syntactic supervision terms relative to standard next-token prediction ($\lambda_{\text{mtp}} = 0.3$ and $\lambda_{\text{syn}} = 0.1$ in our full \textsc{SyntDiaLLM} runs). During evaluation, we also track the variance of predicted tree depths across held-out sentences (\textit{Syntax Head Var.}) as a diagnostic measure of whether the auxiliary regression head produces non-constant predictions rather than collapsing to a constant mean.

\paragraph{Robustness to Parser Noise and Non-Standard Constructs.}

Because off-the-shelf dependency parsers are trained primarily on mainstream English varieties, dialect-specific constructions (e.g., copula deletion, invariant tags, or discourse particles) may occasionally yield noisy parse trees. Rather than enforcing rigid attachment structures, \textsc{SyntDiaLLM} uses coarse sentence-level tree depth as a lightweight, low-weighted auxiliary regularizer ($\lambda_{\mathrm{syn}}=0.1$) under an MAE objective, reducing reliance on individual dependency attachments. Although this does not eliminate the impact of parser errors, it limits the relative contribution of noisy syntactic targets to the overall training objective. Where valid syntactic targets are unavailable, training falls back to standard $\mathcal{L}_{\mathrm{NTP}}+\lambda_{\mathrm{mtp}}\mathcal{L}_{\mathrm{MTP}}$ supervision.

\begin{figure*}
    \centering
    \includegraphics[width=1\linewidth]{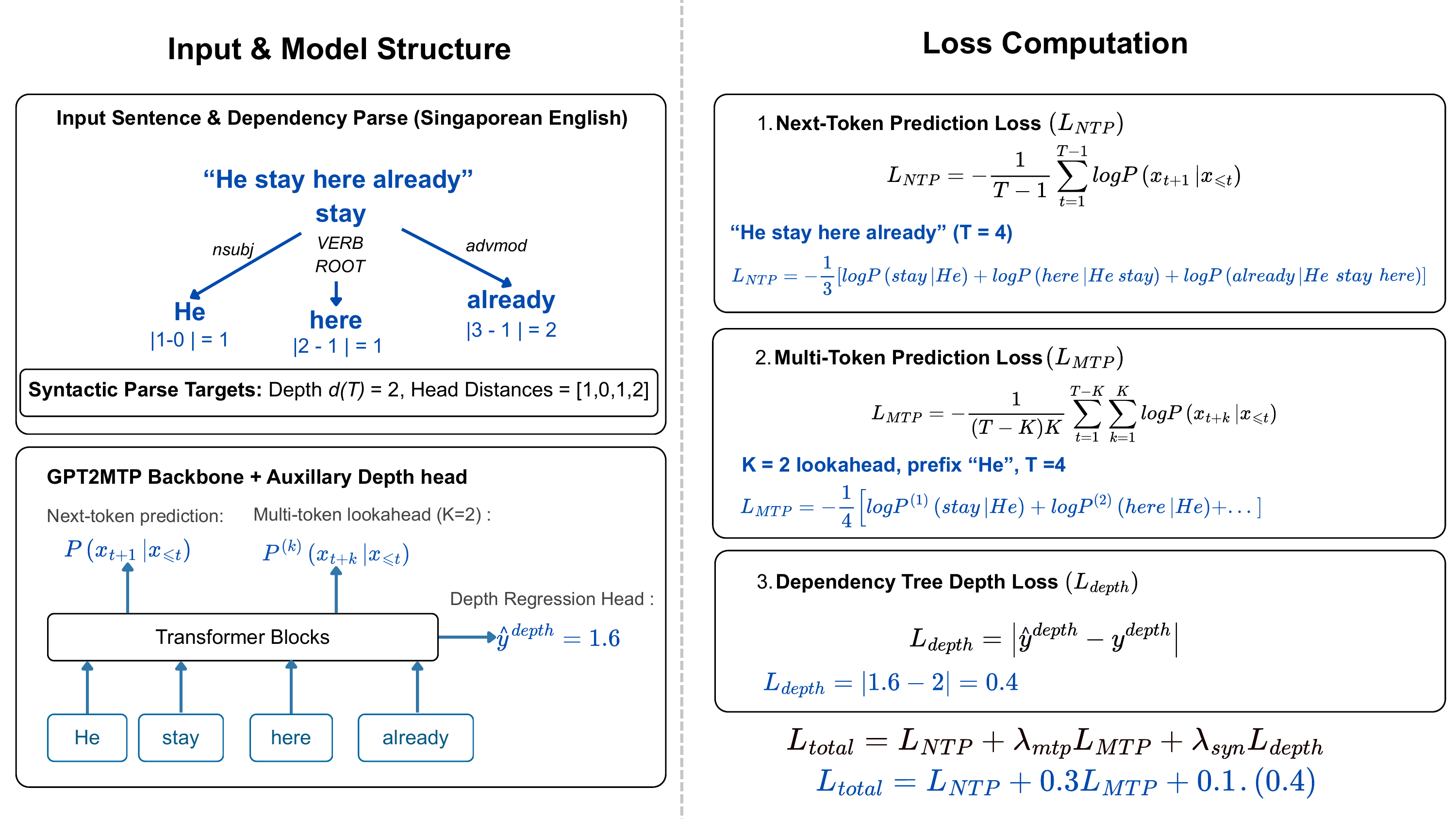}
    \caption{Illustrative example of how the training loss is computed in \textsc{SyntDiaLLM} on the Singaporean English sentence ``He stay here already.'' ($T=4$, lookahead $K=2$, with an illustrative predicted tree depth $\hat{y}^{\mathrm{depth}}=1.6$). \textbf{Left:} The syntactic parse tree and its associated tree-depth target ($d(\mathcal{T})=2$), alongside the GPT-2 backbone with an auxiliary regression head. \textbf{Right:} Step-by-step computation of the three joint objectives in Equation~4: standard next-token prediction ($\mathcal{L}_{\mathrm{NTP}}$), multi-token lookahead prediction ($\mathcal{L}_{\mathrm{MTP}}$), and dependency tree-depth loss ($\mathcal{L}_{\mathrm{depth}}$), aggregated with weights $\lambda_{\mathrm{mtp}}=0.3$ and $\lambda_{\mathrm{syn}}=0.1$.}
    \label{fig:loss_worked_example}
\end{figure*}

Figure~\ref{fig:loss_worked_example} illustrates the three-loss computation on a Singaporean English sentence (``He stay here already.''), which exhibits characteristic dialectal syntax through an uninflected main verb and clause-final completive adverb. The dependency parse assigns \textit{stay} as the root with depth $d(\mathcal{T})=2$, providing a structural target alongside next-token and multi-token predictions. The same formulation applies to other regional syntactic patterns, such as progressive statives in Nigerian English and discourse-final tags in Australian English, without requiring dialect-specific architectural changes.

\subsection{Step 2: Gradual Dialect Curriculum Mixing}

In our initial experimentation, we observed that training directly on high proportions of dialectal text could cause unstable updates and loss spikes during continual pre-training. We therefore schedule dialectal exposure across three progressive curriculum stages: 15\%, 40\%, and 75\% dialect mixing. Across these stages, dialectal text from Australian, Singaporean, and Nigerian English is blended with a reference language variety (in our case, US English) so the model gradually adapts to dialectal clause structure, auxiliary omissions, and discourse usage.

To investigate the contribution of progressive dialect exposure, we additionally evaluate a fixed-mixture configuration in which the dialect proportion remains at 75\% throughout continual pre-training.

\subsection{Step 3: Syntax-Aware Multi-Token Training}

Within each curriculum stage, the model is trained jointly with next-token prediction, multi-token lookahead ($t+2$), and syntactic tree-depth supervision. While $\mathcal{L}_{\mathrm{NTP}}$ and $\mathcal{L}_{\mathrm{MTP}}$ optimize next-token and multi-word lookahead accuracy, $\mathcal{L}_{\mathrm{depth}}$ regularizes sequence representations with respect to hierarchical syntactic depth. This encourages \textsc{SyntDiaLLM} to capture grammatical organization across varieties rather than relying solely on surface token sequences.

\section{Experiment Setup}

We conduct our corpus diagnostics and continual 
pre-training experiments across four varieties from 
the International Corpus of English (ICE): Australian (ICE-AUS), 
Singaporean (ICE-SIN), Nigerian (ICE-NIG), and US 
(ICE-USA) English, alongside an AI-GEN synthetic 
reference set derived from RAID-Bench used in our 
corpus profiling. Table~\ref{tab:ice_stats} 
summarizes the document counts and approximate unique 
word-type vocabulary sizes across these subsets. 
Additional visualisations of corpus scale, vocabulary 
breadth, and latent representation structure across 
varieties are provided in 
Appendix~\ref{app:corpus_visualisations}.

During continual pre-training, we schedule dialectal exposure across three progressive curriculum stages (15\%, 40\%, and 75\% dialect mixing) across three random seeds (42, 43, and 44). We evaluate causal language models from the GPT-2 transformer family \cite{radford2019gpt2} across two backbone configurations, 6-layer DistilGPT-2 (82M parameters) and 12-layer GPT-2 (124M parameters), comparing:

\paragraph{Unadapted Baselines.}
    \texttt{distilgpt2\_base} and \texttt{gpt2\_base}, evaluated directly without continual pre-training.

\paragraph{Standard CPT.} \texttt{distilgpt2\_ntp\_cpt} and \texttt{gpt2\_ntp\_cpt}, trained with the identical 15\% $\rightarrow$ 40\% $\rightarrow$ 75\% dialect curriculum using only standard next-token prediction ($\lambda_{\mathrm{mtp}}=0$, $\lambda_{\mathrm{syn}}=0$). Also, referred to as NTP-CPT.

\paragraph{\textsc{SyntDiaLLM}.}
\texttt{distilgpt2\_syntdiallm} and \texttt{gpt2\_syntdiallm}, trained with the full curriculum, multi-token lookahead ($K=2$, $\lambda_{\mathrm{mtp}}=0.3$), and dependency tree-depth supervision ($\lambda_{\mathrm{syn}}=0.1$).

\paragraph{Structural Ablations (on GPT-2).}
(i) \textit{w/o Tree Depth} ($\lambda_{\mathrm{syn}}=0$), isolating lookahead and curriculum; (ii) \textit{w/o Lookahead} ($\lambda_{\mathrm{mtp}}=0$), isolating tree-depth supervision and curriculum; and (iii) \textit{w/o Curriculum}, fixing dialect exposure at 75\% throughout training without staged progression.

\begin{table}[t]
\centering
\setlength{\tabcolsep}{4pt}
\begin{tabularx}{\columnwidth}{@{}Xrr@{}}
\hline
\textbf{Corpus / Variety} & \textbf{Documents} & \textbf{Word Types} \\
\hline
\textsc{ICE-NIG} (Nigerian) & $\approx 1{,}400$ & $\approx 34{,}000$ \\
\textsc{ICE-AUS} (Australian) & $\approx 500$ & $\approx 39{,}000$ \\
\textsc{ICE-SIN} (Singaporean) & $\approx 500$ & $\approx 36{,}000$ \\
\textsc{ICE-USA} (US) & $\approx 200$ & $\approx 28{,}000$ \\
\textsc{AI-GEN} (Synthetic) & $1{,}000$ & $\approx 11{,}000$\\
\hline
\end{tabularx}
\caption{Document counts and approximate unique word-type vocabulary sizes across the ICE dialectal subsets and the \textsc{AI-GEN} diagnostic corpus.}
\label{tab:ice_stats}
\end{table}

\paragraph{Intrinsic Dialectal Benchmark.}

On our held-out intrinsic benchmark (1,000 sentence pairs per variety across US, Singaporean, Australian, and Nigerian English), each pair contrasts a target utterance sampled from held-out ICE test documents (strictly disjoint from all continual pre-training splits) against a reference utterance sampled from held-out ICE-USA documents, with held-out ICE-USA paired against regional utterances for the US profile.

We report dialect preference accuracy (\textit{Pref. Acc}), the percentage of pairwise comparisons in which the model assigns higher sequence likelihood to the target dialectal candidate than to its control counterpart, under both total sequence log-likelihood
($\sum_{t=1}^{T}\log P_{\theta}(x_t\mid x_{<t})$)
and length-normalized per-token log-likelihood
($\frac{1}{T}\sum_{t=1}^{T}\log P_{\theta}(x_t\mid x_{<t})$).
Length-normalized scoring reduces the influence of sequence-length differences caused by dialectal contractions or auxiliary omissions.

Alongside preference accuracy, we report dialect and control perplexities, perplexity ratio (dialect over control perplexity), and syntax head variance. Since the paired utterances are sampled from different corpus distributions rather than constructed as semantically equivalent minimal pairs, preference accuracy is interpreted as a measure of relative dialect likelihood rather than a direct measure of grammatical competence.

\paragraph{Downstream Zero-Shot Paraphrase Evaluation.}

For downstream zero-shot paraphrase identification on the first $N=2,000$ pairs of the Quora Question Pairs (QQP) validation set (maximum sequence length 256), each pair is formatted using a fixed zero-shot prompt template (detailed in Appendix~A) and scored via next-token logit comparison between ``yes'' (class 1) and ``no'' (class 0).

We compare standard unperturbed accuracy (\textit{Std}) against dialect-perturbed accuracy (\textit{Pert}) generated via morphosyntactic-only Multi-VALUE transformations (\texttt{morphosyntax=True}, \texttt{lexical=False}; 1,992 cached rules) applied to \texttt{question2} for Australian (AUS$_{\mathrm{E}}$), Nigerian (NIG$_{\mathrm{E}}$), and Singaporean (SING$_{\mathrm{E}}$) English \cite{ziems2023multivalue}, reporting accuracy drop (\textit{Std} $-$ \textit{Pert}) and prediction flip rate (\textit{Flip}).

Negative accuracy drop values indicate higher accuracy on dialect-perturbed inputs than on unperturbed inputs. For continual pre-trained configurations, we report the mean and standard deviation across three random seeds.

\section{Results}

We report results along two evaluation axes: (1) training dynamics and intrinsic dialect preference and perplexity benchmarks across progressive continual pre-training (CPT) stages, and (2) downstream zero-shot QQP paraphrase identification and prediction consistency under Multi-VALUE morphosyntactic perturbations.

\subsection{Corpus Diagnostics and Latent Representation Geometry}

Across the human corpora, vocabulary breadth does not scale linearly with document count (Table~\ref{tab:ice_stats}): ICE-AUS and ICE-SIN maintain the largest unique vocabularies despite having roughly a third as many documents as ICE-NIG. Meanwhile, AI-GEN exhibits a substantially narrower observed vocabulary, containing fewer than one-third as many unique word types as the regional human varieties. Although unique word-type counts are influenced by corpus length and composition, these observations highlight differences in lexical distributions across the corpora.

In latent representation space (Figure~\ref{fig:corpus_diagnostics_2} in Appendix~\ref{app:latent_geometry}), 2D PCA (capturing 79.8\% of total variance) and pairwise cosine distances show that ICE-USA, ICE-AUS, and ICE-SIN cluster tightly together (cosine distances 0.0139--0.0358), whereas ICE-NIG separates sharply along PC1 with much larger distances from the other human varieties (0.4019-0.5348). Moreover, AI-GEN lies substantially closer to ICE-USA (0.1917) than to ICE-NIG (0.7337), highlighting distributional differences relevant to adapting language models from US English to varieties such as Nigerian English.

\subsection{CPT Results}

The cross-entropy loss trajectories across the progressive dialect curriculum stages are presented in Appendix~\ref{app:training_dynamics}. Loss generally decreases between the initial and intermediate stages, although subsequent trajectories differ across model configurations.

Table~\ref{tab:dialect_benchmark} summarizes length-normalized preference accuracy and dialect perplexity across the evaluated configurations. Full intrinsic benchmark results are provided in Appendix~\ref{app:intrinsic_results}.

Relative to unadapted GPT-2, \textsc{SyntDiaLLM} substantially reduces held-out perplexity across US (142.4 $\rightarrow$ 20.3), Singaporean (224.5 $\rightarrow$ 26.1), Australian (178.0 $\rightarrow$ 64.0), and Nigerian English (244.5 $\rightarrow$ 68.6). These values remain comparable to standard NTP-CPT, suggesting that much of the intrinsic improvement arises from continual exposure to ICE training distributions.

Length-normalized preference accuracy improves on US and Singaporean English but decreases on Australian and Nigerian English, with similar patterns observed for NTP-CPT. Despite reductions in absolute perplexity, Australian and Nigerian English retain relatively high perplexity ratios (3.15 and 3.37, respectively).

Removing tree-depth supervision or multi-token lookahead produces minor differences in intrinsic performance, whereas the fixed 75\% dialect mixture achieves lower perplexity ratios for Australian (2.49) and Nigerian English (2.85). The full GPT-2 configuration maintains non-zero syntax head variance across all four varieties (1.28--2.56).

Overall, \textsc{SyntDiaLLM} achieves intrinsic performance comparable to standard NTP-CPT, with the benefits of structural supervision becoming more apparent in the downstream evaluation.

\begin{table*}[t]
\centering
\setlength{\tabcolsep}{2.5pt}
\begin{tabular}{@{}lcccc@{}}
\toprule
\textbf{Model} & \textbf{US} & \textbf{SIN} &
\textbf{AUS} & \textbf{NIG} \\
\midrule

\multicolumn{5}{@{}l}{\textit{DistilGPT-2 (82M)}} \\
Base
& 40.6/199.5 & 45.7/215.4 & 59.4/301.7 & 43.4/309.1 \\
NTP-CPT
& 86.8/23.5 & 47.7/31.2 & 13.2/77.5 & 10.9/87.3 \\
\textsc{SyntDiaLLM}
& 86.8/23.9 & 47.6/31.4 & 13.2/79.8 & 10.9/88.9 \\

\midrule

\multicolumn{5}{@{}l}{\textit{GPT-2 (124M)}} \\
Base
& 45.2/142.4 & 26.4/224.5 & 54.8/178.0 & 36.1/244.5 \\
NTP-CPT
& 86.1/19.9 & 47.6/26.0 & 13.9/60.3 & 11.3/67.7 \\
\textsc{SyntDiaLLM}
& 86.2/20.3 & 47.6/26.1 & 13.8/64.0 & 11.2/68.6 \\
\quad w/o Tree Depth
& 86.3/20.2 & 47.9/26.0 & 13.7/63.8 & 11.3/68.3 \\
\quad w/o Lookahead
& 86.1/20.2 & 47.5/26.1 & 13.9/61.6 & 11.3/68.7 \\
\quad w/o Curriculum
& 83.5/21.9 & 49.4/26.1 & 16.5/54.6 & 14.8/62.4 \\

\bottomrule
\end{tabular}

\caption{Intrinsic dialectal benchmark results 
(1,000 pairs per variety). Each cell reports 
length-normalized preference accuracy (\%) / dialect 
perplexity. Results are averaged across three random 
seeds for continual pre-trained configurations. 
Full results, including standard deviations, control 
perplexity, perplexity ratios, and syntax head 
variance, are provided in Appendix~\ref{app:intrinsic_results}.}

\label{tab:dialect_benchmark}
\end{table*}

\subsection{Downstream Task}
Table~\ref{tab:qqp_downstream} presents zero-shot paraphrase identification results on QQP ($N=2,000$) across standard validation pairs and morphosyntactic Multi-VALUE perturbations (AUS$_{\mathrm{E}}$, NIG$_{\mathrm{E}}$, and SING$_{\mathrm{E}}$) \cite{ziems2023multivalue}.

\paragraph{Gains Over Base GPT-2 and Standard CPT.}
On the 12-layer GPT-2 backbone, standard NTP-CPT reduces standard QQP accuracy relative to the unadapted model (42.60\% $\rightarrow$ 41.08 $\pm$ 2.26\%). By contrast, \textsc{SyntDiaLLM} achieves 44.23 $\pm$ 3.26\%, improving upon base GPT-2 and NTP-CPT by 1.63 and 3.15 percentage points, respectively.

\textsc{SyntDiaLLM} also achieves the highest mean accuracy among GPT-2 configurations across Australian (45.37 $\pm$ 2.76\%), Nigerian (45.85 $\pm$ 3.06\%), and Singaporean English (47.27 $\pm$ 3.23\%) perturbations, increasing mean perturbed accuracy from 42.91\% for NTP-CPT to 46.16\%.

\paragraph{Ablation Study.}
Removing any single component of \textsc{SyntDiaLLM} on GPT-2 lowers mean downstream accuracy across all four evaluation settings:
\begin{table*}[!ht]
\centering
\begin{tabular}{@{}lcccc@{}}
\toprule
\textbf{Dialect / Model} & \textbf{Std} & \textbf{Pert} & \textbf{Drop} & \textbf{Flip} \\
\midrule
\multicolumn{5}{@{}l}{\textbf{Australian English (\textsc{AusE})}} \\
\texttt{distilgpt2\_base}               & $60.15\%$          & $59.95\%$          & $+0.20$ & $4.85\%$ \\
\texttt{gpt2\_base}                     & $42.60\%$          & $41.50\%$          & $+1.10$ & $12.90\%$ \\
\texttt{distilgpt2\_ntp\_cpt}           & $41.02 \pm 1.21\%$ & $41.95 \pm 1.13\%$ & $-0.93$ & $9.78 \pm 2.40\%$ \\
\texttt{distilgpt2\_syntdiallm}         & $40.28 \pm 2.66\%$ & $41.35 \pm 2.98\%$ & $-1.07$ & $5.77 \pm 2.60\%$ \\
\texttt{gpt2\_ntp\_cpt}                 & $41.08 \pm 2.26\%$ & $42.37 \pm 2.34\%$ & $-1.28$ & $11.57 \pm 0.56\%$ \\
\texttt{gpt2\_syntdiallm} (ours)        & $\mathbf{44.23 \pm 3.26\%}$ & $\mathbf{45.37 \pm 2.76\%}$ & $-1.13$ & $13.38 \pm 1.56\%$ \\
\quad -- w/o Tree Depth                 & $41.22 \pm 2.07\%$ & $42.53 \pm 2.06\%$ & $-1.32$ & $11.32 \pm 0.44\%$ \\
\quad -- w/o Lookahead                  & $42.42 \pm 1.44\%$ & $43.68 \pm 1.39\%$ & $-1.27$ & $12.40 \pm 1.53\%$ \\
\quad -- w/o Curriculum                 & $42.17 \pm 4.51\%$ & $43.38 \pm 4.63\%$ & $-1.22$ & $12.13 \pm 1.50\%$ \\
\midrule
\multicolumn{5}{@{}l}{\textbf{Nigerian English (\textsc{NigE})}} \\
\texttt{distilgpt2\_base}               & $60.15\%$          & $60.60\%$          & $-0.45$ & $3.65\%$ \\
\texttt{gpt2\_base}                     & $42.60\%$          & $42.90\%$          & $-0.30$ & $11.30\%$ \\
\texttt{distilgpt2\_ntp\_cpt}           & $41.02 \pm 1.21\%$ & $41.23 \pm 1.23\%$ & $-0.22$ & $6.78 \pm 1.71\%$ \\
\texttt{distilgpt2\_syntdiallm}         & $40.28 \pm 2.66\%$ & $40.30 \pm 2.41\%$ & $-0.02$ & $4.45 \pm 2.08\%$ \\
\texttt{gpt2\_ntp\_cpt}                 & $41.08 \pm 2.26\%$ & $42.27 \pm 2.13\%$ & $-1.18$ & $9.12 \pm 1.20\%$ \\
\texttt{gpt2\_syntdiallm} (ours)        & $\mathbf{44.23 \pm 3.26\%}$ & $\mathbf{45.85 \pm 3.06\%}$ & $-1.62$ & $11.42 \pm 1.88\%$ \\
\quad -- w/o Tree Depth                 & $41.22 \pm 2.07\%$ & $42.72 \pm 2.03\%$ & $-1.50$ & $9.93 \pm 1.15\%$ \\
\quad -- w/o Lookahead                  & $42.42 \pm 1.44\%$ & $43.38 \pm 1.98\%$ & $-0.97$ & $10.42 \pm 1.65\%$ \\
\quad -- w/o Curriculum                 & $42.17 \pm 4.51\%$ & $43.40 \pm 4.60\%$ & $-1.23$ & $9.60 \pm 0.59\%$ \\
\midrule
\multicolumn{5}{@{}l}{\textbf{Singaporean English (\textsc{SingE})}} \\
\texttt{distilgpt2\_base}               & $60.15\%$          & $60.85\%$          & $-0.70$ & $5.65\%$ \\
\texttt{gpt2\_base}                     & $42.60\%$          & $42.80\%$          & $-0.20$ & $16.50\%$ \\
\texttt{distilgpt2\_ntp\_cpt}           & $41.02 \pm 1.21\%$ & $43.30 \pm 1.73\%$ & $-2.28$ & $14.10 \pm 3.53\%$ \\
\texttt{distilgpt2\_syntdiallm}         & $40.28 \pm 2.66\%$ & $41.87 \pm 3.43\%$ & $-1.58$ & $9.45 \pm 4.53\%$ \\
\texttt{gpt2\_ntp\_cpt}                 & $41.08 \pm 2.26\%$ & $44.08 \pm 2.33\%$ & $-3.00$ & $15.43 \pm 1.27\%$ \\
\texttt{gpt2\_syntdiallm} (ours)        & $\mathbf{44.23 \pm 3.26\%}$ & $\mathbf{47.27 \pm 3.23\%}$ & $-3.03$ & $19.45 \pm 3.12\%$ \\
\quad -- w/o Tree Depth                 & $41.22 \pm 2.07\%$ & $44.48 \pm 1.84\%$ & $-3.27$ & $16.65 \pm 1.07\%$ \\
\quad -- w/o Lookahead                  & $42.42 \pm 1.44\%$ & $44.60 \pm 1.87\%$ & $-2.18$ & $17.65 \pm 3.31\%$ \\
\quad -- w/o Curriculum                 & $42.17 \pm 4.51\%$ & $45.12 \pm 5.23\%$ & $-2.95$ & $17.57 \pm 3.74\%$ \\
\bottomrule
\end{tabular}
\caption{Zero-shot QQP ($N = 2{,}000$, morphosyntactic-only perturbations on \texttt{question2}, mean $\pm$ std across 3 random seeds) standard accuracy (\textbf{Std}), dialect-perturbed accuracy (\textbf{Pert}), drop ($\text{Std} - \text{Pert}$), and flip rate (\textbf{Flip}) across \textsc{AusE}, \textsc{NigE}, and \textsc{SingE} \cite{ziems2023multivalue}. Bold highlights the strongest GPT-2 backbone result.}
\label{tab:qqp_downstream}
\end{table*}
\begin{itemize}
    \item \textbf{Without tree-depth supervision} ($\lambda_{\mathrm{syn}}=0$) produces the largest reduction in standard QQP accuracy (44.23\% $\rightarrow$ 41.22\%), with perturbed accuracy decreasing by 2.79--3.13 percentage points across dialects.

    \item \textbf{Without multi-token lookahead} ($\lambda_{\mathrm{mtp}}=0$) reduces standard QQP accuracy by 1.81 percentage points (44.23\% $\rightarrow$ 42.42\%) and lowers SING$_{\mathrm{E}}$ accuracy by 2.67 percentage points (47.27\% $\rightarrow$ 44.60\%).

    \item \textbf{Without progressive curriculum} (fixed 75\% dialect mixture) reduces standard QQP accuracy by 2.06 percentage points (44.23\% $\rightarrow$ 42.17\%) while increasing cross-seed standard deviation (4.51 vs. 3.26 percentage points). This suggests a potential benefit of gradual mixing, although differences in cumulative dialect exposure may also contribute to the observed results.
\end{itemize}

These results suggest complementary contributions from the individual components, although the observed cross-seed variability warrants caution when interpreting the magnitude of the improvements.

\paragraph{Backbone-Dependent Effects.}
Comparing backbones across the adaptation configurations reveals differences in their response to structural supervision. While unadapted \texttt{distilgpt2\_base} (6 layers, 82M) achieves higher zero-shot QQP accuracy (60.15\%) than unadapted \texttt{gpt2\_base} (42.60\%), standard NTP-CPT reduces both backbones to approximately 41\% accuracy (41.02\% vs. 41.08\%).

Applying \textsc{SyntDiaLLM} to DistilGPT-2 yields the lowest prediction flip rates among the adapted models (5.77\% AUS$_{\mathrm{E}}$, 4.45\% NIG$_{\mathrm{E}}$, and 9.45\% SING$_{\mathrm{E}}$; 6.56\% mean compared with 10.22\% for \texttt{distilgpt2\_ntp\_cpt}) but does not recover downstream accuracy (40.28 $\pm$ 2.66\% Std).

In contrast, the 12-layer GPT-2 backbone benefits from the combination of multi-token lookahead and syntactic tree-depth supervision in terms of standard and dialect-perturbed mean accuracy, although its prediction flip rates increase relative to standard NTP-CPT. These findings suggest that the effectiveness of structural supervision during continual pre-training differs across the evaluated backbones.

\section{Error Analysis}

An analysis of prediction flip rates, morphosyntactic perturbations, and relative dialect likelihood across Australian, Nigerian, and Singaporean English highlights three primary observations concerning cross-dialect behavior:

\begin{enumerate}
    \item \textbf{Prediction sensitivity despite improved accuracy:}
    Across the QQP evaluation set, \textsc{SyntDiaLLM} on GPT-2 exhibits flip rates of 13.38\% (AUS$_{\mathrm{E}}$), 11.42\% (NIG$_{\mathrm{E}}$), and 19.45\% (SING$_{\mathrm{E}}$). Despite these prediction changes, dialect-perturbed accuracy exceeds standard accuracy, with reported accuracy drops of $-1.13$, $-1.62$, and $-3.03$ percentage points, respectively. However, the mean prediction flip rate increases from 12.04\% for standard NTP-CPT to 14.75\% for \textsc{SyntDiaLLM}, indicating that improved aggregate accuracy does not necessarily correspond to greater prediction consistency under dialectal variation.

    \item \textbf{Morphosyntactic shifts on borderline QQP pairs:}
    Altering auxiliaries, copulas, or interrogative tags on \texttt{question2} can modify surface structural overlap with \texttt{question1} (e.g., ``Has she already finished the task?'' $\rightarrow$ ``She already finish the task or not?'' in SING$_{\mathrm{E}}$, or ``How can I improve my spoken English?'' $\rightarrow$ ``How I go fit improve my spoken English?'' in NIG$_{\mathrm{E}}$). Conversely, omitting function words or simplifying clause structure may obscure subtle distinctions in intent or conditionality between non-paraphrases (e.g., ``Does he live in Singapore?'' $\rightarrow$ ``He stay Singapore?''). These examples illustrate how morphosyntactic variation may influence zero-shot paraphrase predictions.

    \item \textbf{Persistent relative dialect likelihood disparities:}
    While \textsc{SyntDiaLLM} substantially reduces absolute dialect perplexity, Australian and Nigerian English retain relatively high perplexity ratios of 3.15 and 3.37, respectively (Table \ref{tab:arch_bench}). In particular, Nigerian English perplexity decreases from 244.5 to 68.6 relative to unadapted GPT-2, although its relative perplexity ratio increases from 1.72 to 3.37. These observations suggest that continual pre-training improves absolute language modeling performance without necessarily resolving relative distributional differences across English varieties.
\end{enumerate}

\section{Conclusion}

We presented \textsc{SyntDiaLLM} for syntax-aware continual pre-training across Australian, Singaporean, Nigerian, and US English. By combining progressive dialect curriculum mixing, multi-token lookahead ($t+2$), and dependency-derived syntactic tree-depth supervision, our approach substantially lowers held-out dialect perplexity relative to unadapted models while achieving intrinsic performance comparable to standard NTP-CPT.

On GPT-2, \textsc{SyntDiaLLM} improves standard zero-shot QQP accuracy from 42.60\% (base) and 41.08\% (NTP-CPT) to 44.23\%, while improving mean dialect-perturbed accuracy by 3.25 percentage points over NTP-CPT. Component-level ablations suggest complementary contributions from the proposed training components, while cross-backbone comparisons highlight differences in their effectiveness. These findings demonstrate the potential of syntax-aware continual pre-training, although relative dialect likelihood disparities and prediction sensitivity remain challenges.

\section*{Limitations}

The ICE subsets differ in corpus volume and cover four national varieties, so findings may not generalize to all global or lower-resource English dialects. Furthermore, intrinsic dialect preference scores may be influenced by differences in corpus composition and lexical distribution, as the paired utterances are not constructed as semantically equivalent minimal pairs.

In addition, downstream QQP evaluation relies on synthetic morphosyntactic perturbations from Multi-VALUE, which approximate rather than fully replace naturally occurring dialectal paraphrase data, and zero-shot causal scoring exhibits modest overall accuracy alongside potential sensitivity to class priors and prompt formulation.

From a modeling perspective, syntactic supervision depends on an off-the-shelf dependency parser trained predominantly on mainstream English, which can introduce structural noise on non-standard dialectal constructions; incorporating dialect-adapted parsers or uncertainty-weighted syntactic targets is a natural extension.

The fixed-mixture curriculum ablation may reflect differences in cumulative dialect exposure in addition to progressive scheduling. Finally, experiments focus on GPT-2 scale backbones (82M and 124M parameters) \cite{radford2019gpt2}, with variability across random seeds and contrasting outcomes across the two evaluated backbones, leaving larger language models and broader downstream benchmarks for future investigation.


\bibliography{custom}

\appendix

\section{Zero-Shot QQP Prompt and Scoring Details}
\label{app:qqp_prompt}

For zero-shot paraphrase evaluation on Quora Question Pairs (QQP), each example $(q_1, q_2)$ is formatted with the following fixed prompt template:
\begin{verbatim}
Determine whether Question 1 and Question 2 
are duplicate questions with the same 
meaning.
Question 1: <q1>
Question 2: <q2>
Duplicate:
\end{verbatim}
We extract next-token logits at the final token position and compare the candidate tokens ``\texttt{yes}'' (class 1) and ``\texttt{no}'' (class 0), predicting duplicate ($\hat{y}=1$) when $\ell(\text{``yes''}) \ge \ell(\text{``no''})$ and non-duplicate ($\hat{y}=0$) otherwise. All models are evaluated under the identical prompt template, maximum sequence length ($256$), and evaluation protocol across both unperturbed pairs and Multi-VALUE morphosyntactic perturbations ($1{,}992$ cached rules) applied to \texttt{question2}.

\section{Additional Corpus Visualisations}
\label{app:corpus_visualisations}

\subsection{Corpus Statistics}
\label{app:corpus_statistics}

\begin{figure}[!ht]
    \centering
    \includegraphics[width=1\linewidth]{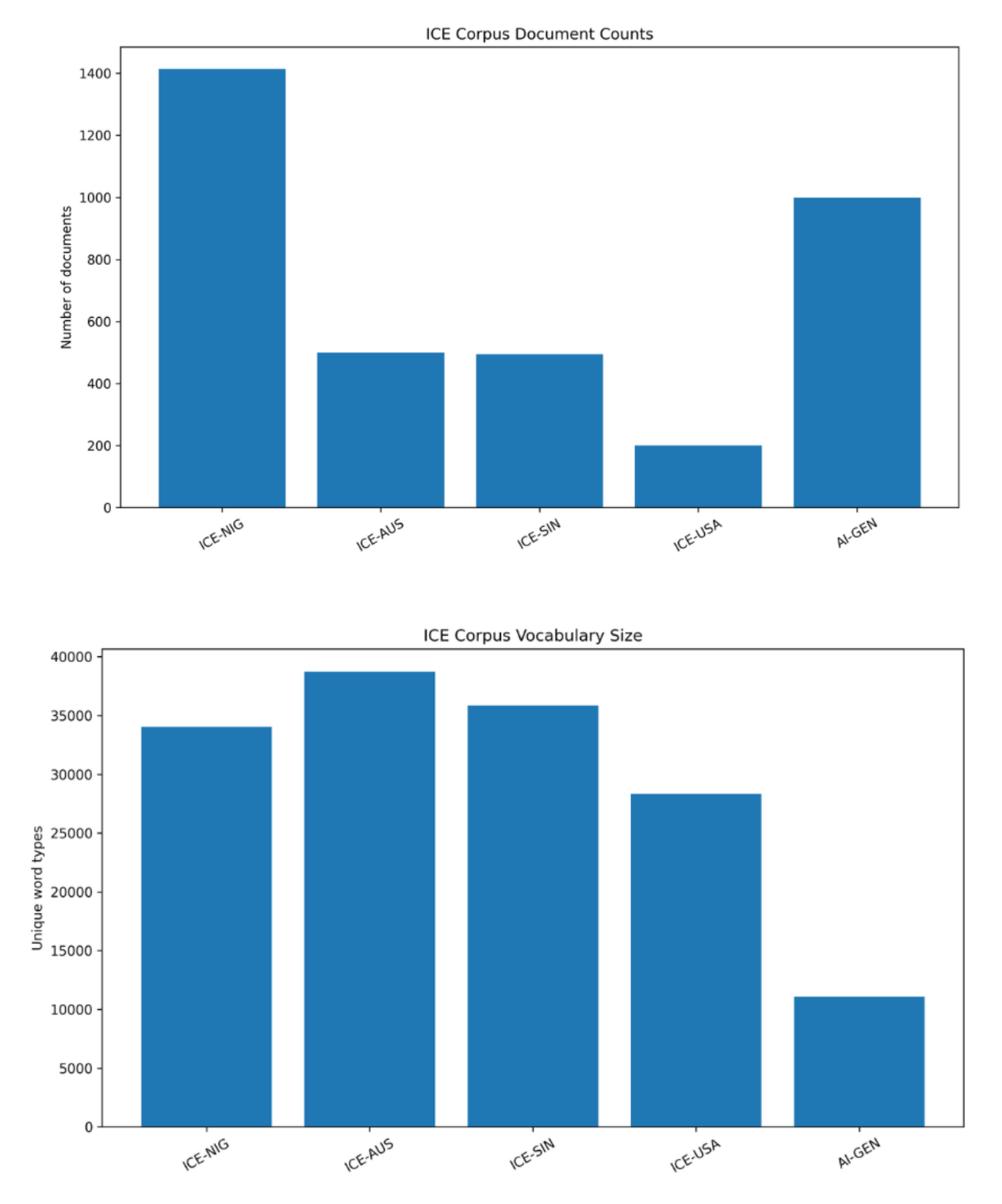}
      \caption{Corpus and representation diagnostics across \textsc{ICE-NIG}, \textsc{ICE-AUS}, \textsc{ICE-SIN}, \textsc{ICE-USA}, and the \textsc{AI-GEN} synthetic anchor: document counts (top), and unique word-type vocabulary sizes (bottom)}
    \label{fig:corpus_diagnostics}
\end{figure}

Figure~\ref{fig:corpus_diagnostics} provides complementary 
visualisations of the document counts and unique word-type 
vocabulary sizes reported in Table~\ref{tab:ice_stats} 
across the four ICE varieties and the AI-GEN reference corpus.

\subsection{Latent Representation Geometry}
\label{app:latent_geometry}

\begin{figure}[!ht]
    \centering
    \includegraphics[width=1\linewidth]{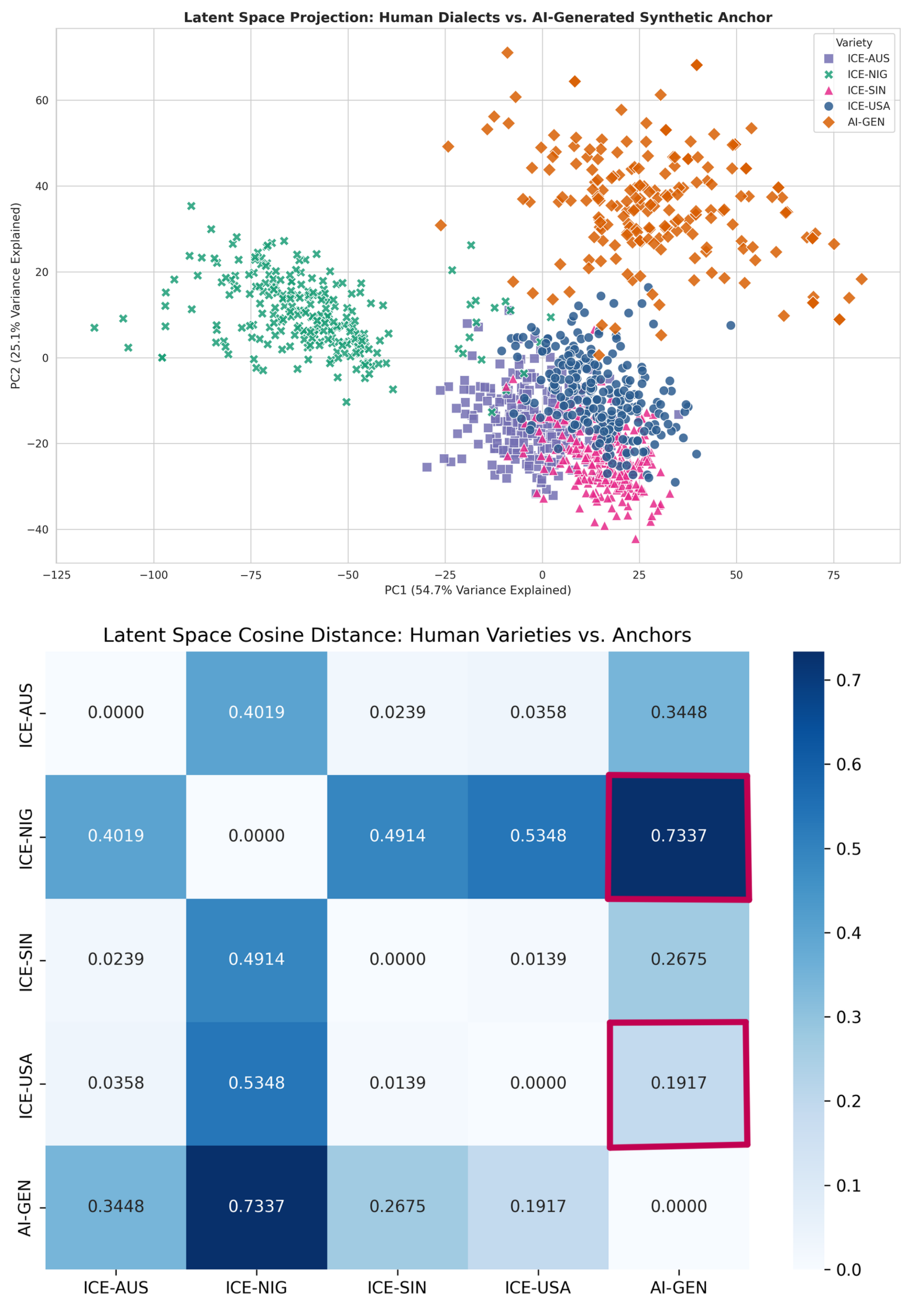}
      \caption{Corpus and representation diagnostics across \textsc{ICE-NIG}, \textsc{ICE-AUS}, \textsc{ICE-SIN}, \textsc{ICE-USA}, and the \textsc{AI-GEN} synthetic anchor: 2D PCA projection of hidden representations (top), and pairwise latent cosine distance (bottom).}
    \label{fig:corpus_diagnostics_2}
\end{figure}

Figure~\ref{fig:corpus_diagnostics_2} illustrates the latent 
representation geometry across Australian, Singaporean, 
Nigerian, and US English, alongside the AI-GEN synthetic 
reference corpus, using two-dimensional PCA and pairwise 
cosine distances.

\section{Extended Continual Pre-training Results}
\label{app:extended_cpt}

\subsection{Training Loss Trajectories}
\label{app:training_dynamics}

\begin{figure*}[!ht]
\centering
\includegraphics[width=0.8\textwidth]{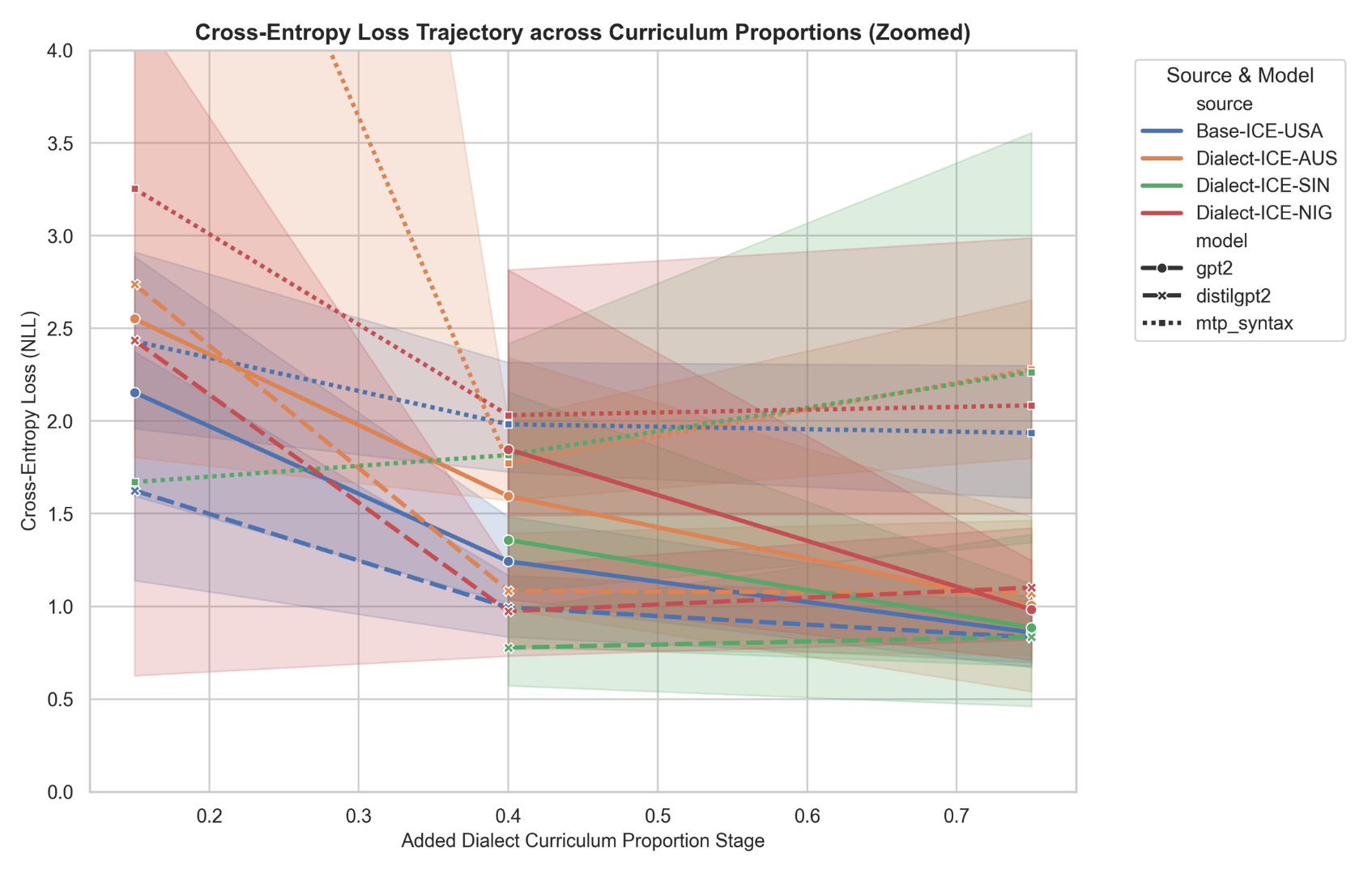}
\caption{Cross-entropy loss (NLL) trajectories across progressive dialect curriculum stages ($0.15$, $0.40$, and $0.75$) for \texttt{gpt2}, \texttt{distilgpt2}, and \texttt{mtp\_syntax} across \textsc{Base-ICE-USA}, \textsc{Dialect-ICE-AUS}, \textsc{Dialect-ICE-SIN}, and \textsc{Dialect-ICE-NIG}. Shaded regions denote variance across runs.}
\label{fig:cpt_curves}
\end{figure*}

Figure~\ref{fig:cpt_curves} illustrates the cross-entropy 
loss trajectories across the progressive dialect curriculum 
stages (0.15, 0.40, and 0.75) for GPT-2, DistilGPT-2, and 
our syntax-aware model across the four ICE varieties.

\subsection{Full Intrinsic Dialectal Benchmark Results}
\label{app:intrinsic_results}

Table~\ref{tab:arch_bench} presents the 
complete intrinsic dialectal benchmark results across 
all model configurations and English varieties, 
complementing the summarized results presented in 
Table~\ref{tab:dialect_benchmark}.

The extended results include length-normalized and 
unnormalized preference accuracy, dialect and control 
perplexities, perplexity ratios, syntax head variance, 
and standard deviations across random seeds where available.

\begin{table*}[!ht]
\centering
\scriptsize
\setlength{\tabcolsep}{4pt}
\begin{tabular}{llccccc}
\toprule
\textbf{Model Variant} & \textbf{Dialect Profile} & \textbf{Pairs} & \textbf{Pref. Acc (\%)} & \textbf{Dialect / Control PPL} & \textbf{PPL Ratio} & \textbf{Syntax Head Var.} \\
\midrule
DistilGPT-2 (Base) & US English & $1{,}000$ & 40.6 (30.9) & 199.5 / 301.7 & 0.66 & -- \\
DistilGPT-2 (Base) & Singaporean English & $1{,}000$ & 45.7 (52.6) & 215.4 / 199.5 & 1.08 & -- \\
DistilGPT-2 (Base) & Australian English & $1{,}000$ & 59.4 (69.1) & 301.7 / 199.5 & 1.51 & -- \\
DistilGPT-2 (Base) & Nigerian English & $1{,}000$ & 43.4 (73.6) & 309.1 / 199.5 & 1.55 & -- \\
\midrule
GPT-2 (Base) & US English & $1{,}000$ & 45.2 (30.9) & 142.4 / 178.0 & 0.80 & -- \\
GPT-2 (Base) & Singaporean English & $1{,}000$ & 26.4 (42.4) & 224.5 / 142.4 & 1.58 & -- \\
GPT-2 (Base) & Australian English & $1{,}000$ & 54.8 (69.1) & 178.0 / 142.4 & 1.25 & -- \\
GPT-2 (Base) & Nigerian English & $1{,}000$ & 36.1 (70.8) & 244.5 / 142.4 & 1.72 & -- \\
\midrule
DistilGPT-2 + \textsc{NTP-CPT} & US English & $1{,}000$ & $86.8 \pm 0.1$ (57.6) & $23.5 \pm 0.0$ / $77.5 \pm 0.5$ & $0.30 \pm 0.00$ & -- \\
DistilGPT-2 + \textsc{NTP-CPT} & Singaporean English & $1{,}000$ & $47.7 \pm 0.2$ (51.0) & $31.2 \pm 0.3$ / $23.5 \pm 0.0$ & $1.33 \pm 0.01$ & -- \\
DistilGPT-2 + \textsc{NTP-CPT} & Australian English & $1{,}000$ & $13.2 \pm 0.1$ (42.4) & $77.5 \pm 0.5$ / $23.5 \pm 0.0$ & $3.30 \pm 0.02$ & -- \\
DistilGPT-2 + \textsc{NTP-CPT} & Nigerian English & $1{,}000$ & $10.9 \pm 0.1$ (53.5) & $87.3 \pm 0.9$ / $23.5 \pm 0.0$ & $3.72 \pm 0.04$ & -- \\
\midrule
DistilGPT-2 + \textsc{SyntDiaLLM} & US English & $1{,}000$ & $86.8 \pm 0.1$ (57.6) & $23.9 \pm 0.0$ / $79.8 \pm 0.7$ & $0.30 \pm 0.00$ & $1.71 \pm 0.07$ \\
DistilGPT-2 + \textsc{SyntDiaLLM} & Singaporean English & $1{,}000$ & $47.6 \pm 0.3$ (51.0) & $31.4 \pm 0.3$ / $23.9 \pm 0.0$ & $1.31 \pm 0.01$ & $1.26 \pm 0.08$ \\
DistilGPT-2 + \textsc{SyntDiaLLM} & Australian English & $1{,}000$ & $13.2 \pm 0.1$ (42.4) & $79.8 \pm 0.7$ / $23.9 \pm 0.0$ & $3.34 \pm 0.03$ & $0.91 \pm 0.04$ \\
DistilGPT-2 + \textsc{SyntDiaLLM} & Nigerian English & $1{,}000$ & $10.9 \pm 0.2$ (53.4) & $88.9 \pm 0.8$ / $23.9 \pm 0.0$ & $3.72 \pm 0.03$ & $1.34 \pm 0.20$ \\
\midrule
GPT-2 + \textsc{NTP-CPT} & US English & $1{,}000$ & $86.1 \pm 0.2$ (57.3) & $19.9 \pm 0.1$ / $60.3 \pm 0.4$ & $0.33 \pm 0.00$ & -- \\
GPT-2 + \textsc{NTP-CPT} & Singaporean English & $1{,}000$ & $47.6 \pm 0.2$ (49.8) & $26.0 \pm 0.4$ / $19.9 \pm 0.1$ & $1.30 \pm 0.02$ & -- \\
GPT-2 + \textsc{NTP-CPT} & Australian English & $1{,}000$ & $13.9 \pm 0.2$ (42.7) & $60.3 \pm 0.4$ / $19.9 \pm 0.1$ & $3.02 \pm 0.02$ & -- \\
GPT-2 + \textsc{NTP-CPT} & Nigerian English & $1{,}000$ & $11.3 \pm 0.3$ (54.0) & $67.7 \pm 0.8$ / $19.9 \pm 0.1$ & $3.39 \pm 0.03$ & -- \\
\midrule
\textsc{SyntDiaLLM} (Full, GPT-2) & US English & $1{,}000$ & $86.2 \pm 0.1$ (57.4) & $20.3 \pm 0.2$ / $64.0 \pm 1.2$ & $0.32 \pm 0.00$ & $1.87 \pm 0.02$ \\
\textsc{SyntDiaLLM} (Full, GPT-2) & Singaporean English & $1{,}000$ & $47.6 \pm 0.4$ (50.0) & $26.1 \pm 0.6$ / $20.3 \pm 0.2$ & $1.28 \pm 0.03$ & $1.53 \pm 0.07$ \\
\textsc{SyntDiaLLM} (Full, GPT-2) & Australian English & $1{,}000$ & $13.8 \pm 0.1$ (42.6) & $64.0 \pm 1.2$ / $20.3 \pm 0.2$ & $3.15 \pm 0.03$ & $1.28 \pm 0.06$ \\
\textsc{SyntDiaLLM} (Full, GPT-2) & Nigerian English & $1{,}000$ & $11.2 \pm 0.1$ (54.1) & $68.6 \pm 0.8$ / $20.3 \pm 0.2$ & $3.37 \pm 0.03$ & $2.56 \pm 0.19$ \\
\midrule
\quad -- w/o Tree Depth ($\lambda_{\text{syn}}=0$) & US English & $1{,}000$ & $86.3 \pm 0.2$ (57.4) & $20.2 \pm 0.2$ / $63.8 \pm 0.5$ & $0.32 \pm 0.00$ & -- \\
\quad -- w/o Tree Depth ($\lambda_{\text{syn}}=0$) & Singaporean English & $1{,}000$ & $47.9 \pm 0.2$ (49.9) & $26.0 \pm 0.4$ / $20.2 \pm 0.2$ & $1.29 \pm 0.02$ & -- \\
\quad -- w/o Tree Depth ($\lambda_{\text{syn}}=0$) & Australian English & $1{,}000$ & $13.7 \pm 0.2$ (42.6) & $63.8 \pm 0.5$ / $20.2 \pm 0.2$ & $3.15 \pm 0.02$ & -- \\
\quad -- w/o Tree Depth ($\lambda_{\text{syn}}=0$) & Nigerian English & $1{,}000$ & $11.3 \pm 0.1$ (54.0) & $68.3 \pm 0.7$ / $20.2 \pm 0.2$ & $3.37 \pm 0.02$ & -- \\
\midrule
\quad -- w/o Lookahead ($\lambda_{\text{mtp}}=0$) & US English & $1{,}000$ & $86.1 \pm 0.1$ (57.4) & $20.2 \pm 0.1$ / $61.6 \pm 0.4$ & $0.33 \pm 0.00$ & $2.30 \pm 0.08$ \\
\quad -- w/o Lookahead ($\lambda_{\text{mtp}}=0$) & Singaporean English & $1{,}000$ & $47.5 \pm 0.1$ (49.8) & $26.1 \pm 0.4$ / $20.2 \pm 0.1$ & $1.29 \pm 0.02$ & $1.57 \pm 0.04$ \\
\quad -- w/o Lookahead ($\lambda_{\text{mtp}}=0$) & Australian English & $1{,}000$ & $13.9 \pm 0.1$ (42.6) & $61.6 \pm 0.4$ / $20.2 \pm 0.1$ & $3.04 \pm 0.03$ & $1.77 \pm 0.06$ \\
\quad -- w/o Lookahead ($\lambda_{\text{mtp}}=0$) & Nigerian English & $1{,}000$ & $11.3 \pm 0.2$ (54.1) & $68.7 \pm 0.9$ / $20.2 \pm 0.1$ & $3.39 \pm 0.03$ & $3.47 \pm 0.16$ \\
\midrule
\quad -- w/o Curriculum (75\% fixed) & US English & $1{,}000$ & $83.5 \pm 0.2$ (54.8) & $21.9 \pm 0.1$ / $54.6 \pm 0.3$ & $0.40 \pm 0.00$ & $1.73 \pm 0.09$ \\
\quad -- w/o Curriculum (75\% fixed) & Singaporean English & $1{,}000$ & $49.4 \pm 0.2$ (51.3) & $26.1 \pm 0.3$ / $21.9 \pm 0.1$ & $1.19 \pm 0.01$ & $1.51 \pm 0.07$ \\
\quad -- w/o Curriculum (75\% fixed) & Australian English & $1{,}000$ & $16.5 \pm 0.2$ (45.2) & $54.6 \pm 0.3$ / $21.9 \pm 0.1$ & $2.49 \pm 0.02$ & $1.51 \pm 0.16$ \\
\quad -- w/o Curriculum (75\% fixed) & Nigerian English & $1{,}000$ & $14.8 \pm 0.1$ (56.8) & $62.4 \pm 0.7$ / $21.9 \pm 0.1$ & $2.85 \pm 0.01$ & $2.91 \pm 0.16$ \\
\bottomrule
\end{tabular}
\caption{Dialectal benchmark evaluation ($1{,}000$ pairs per dialect, mean $\pm$ std across 3 random seeds) comparing unadapted baselines, standard continual pre-training (\textsc{NTP-CPT}), \textsc{SyntDiaLLM}, and structural ablations across four English varieties. \textbf{Pref. Acc (\%)} reports per-token length-normalized preference accuracy with unnormalized total log-likelihood accuracy in parentheses; \textbf{PPL Ratio} denotes dialect over control perplexity; \textbf{Syntax Head Var.} reports syntactic head variance (`--` where no syntactic head is present).}
\label{tab:arch_bench}
\end{table*}
\end{document}